\documentclass[conference]{IEEEtran}
\IEEEoverridecommandlockouts
\usepackage{times}

\usepackage[numbers]{natbib}
\usepackage{multicol}
\usepackage[bookmarks=true]{hyperref}
\usepackage{graphicx}
\usepackage{float}
\usepackage{amsmath}
\usepackage{booktabs,tabularx}
\usepackage{stfloats}
\usepackage{balance}

\usepackage{tikz}
\usetikzlibrary{positioning,arrows.meta}

\newcommand{\authormark}[1]{\texorpdfstring{\textsuperscript{#1}}{}}
\newcommand{\paperauthors}{Alinjar Dan\authormark{1*}, Iryna Hurova\authormark{1*},
    Karl Kruusamäe\authormark{1}, and Arun Kumar Singh\authormark{1}}
\hypersetup{pdfauthor={\paperauthors}}
\begin{document}

\title{Closed-Loop Symbolic Cost Learning for Bimanual Trajectory Optimization}
\author{\IEEEauthorblockN{\paperauthors}%
    \thanks{\textsuperscript{*}These authors contributed equally to this work.\newline
        \textsuperscript{1}University of Tartu, Narva mnt 18, 51009, Tartu, Estonia\newline
        Alinjar Dan: Post-doc, alinjardannitdgp2014@gmail.com\newline
        Iryna Hurova: Post-graduate student, iryna.gurova@gmail.com\newline
        Karl Kruusamäe: Associate Professor, karl.kruusamae@ut.ee\newline
        Arun Kumar Singh: Associate Professor, aks1812@gmail.com}}

\maketitle
\begin{figure}[b]
    \centering
    \includegraphics[width=0.32\linewidth]{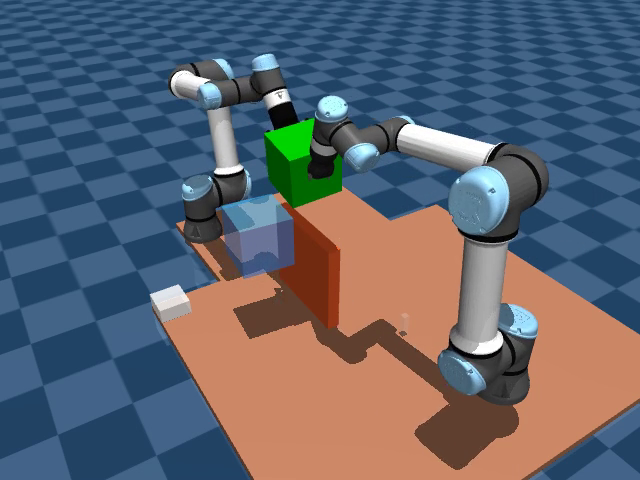}
    \includegraphics[width=0.32\linewidth]{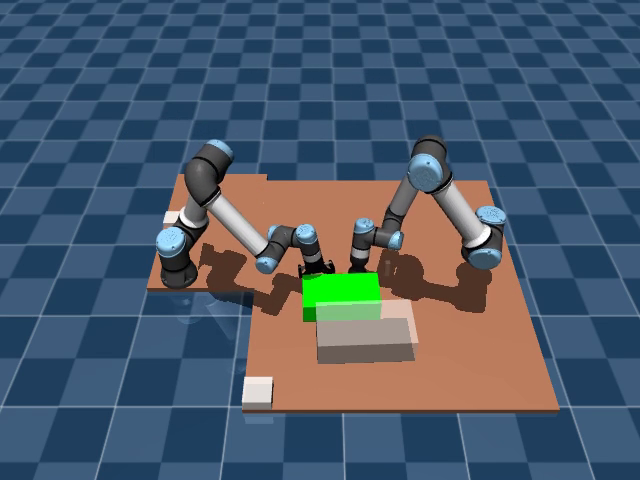}
    \includegraphics[width=0.32\linewidth]{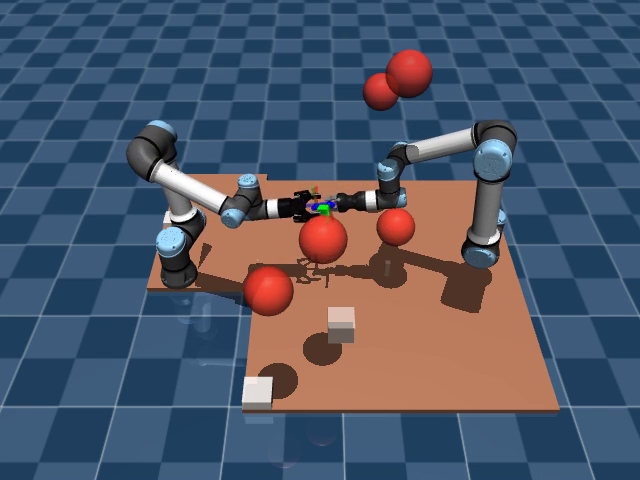}
    \caption{From left to right, dual-arm box lift, dual-arm box push,
    and handover.}
    \label{fig:snapshots}
\end{figure}
\begin{abstract}
Trajectory optimization is a powerful tool for bimanual manipulation, yet its effectiveness depends critically on the cost function. Existing imitation- and reinforcement-learning approaches remain restrictive: tuning weights over predefined terms barely reduces manual feature engineering, whereas black-box neural costs sacrifice interpretability and training stability. We instead leverage the mathematical reasoning and coding capabilities of frontier large language models (LLMs) in an iterative, closed-loop framework where GPT-Astra synthesizes executable symbolic cost functions for a sampling-based planner, evaluates closed-loop rollouts, and refines the objectives accordingly. This automates cost learning end-to-end---removing manual design effort while retaining physically grounded interpretability. Through controlled ablations, we also study how a prior cost, video demonstrations, and execution videos shape iterative cost learning. Across cooperative box lifting, box pushing, and object handover, learned symbolic costs outperform handcrafted baselines even when synthesized from scratch, achieving held-out gains of 72, 42, and 26 percentage points over those baselines at the 500-trajectory design budget that persist across planning budgets.
\end{abstract}

\IEEEpeerreviewmaketitle
\section{Introduction}
\label{sec:introduction}

Trajectory optimization and model predictive control (MPC) are powerful tools for contact-rich bimanual manipulation, where two arms must coordinate approaching, grasping, stabilizing, and passing objects~\cite{lecleach2024contact,aydinoglu2024consensus,krebs2022bimanual,zhun2026dual}. Yet closed-loop performance hinges on the cost function: missing terms, mistimed phase switches, or imbalanced weights easily cause collisions, stalls, or task failure.

Learning costs via imitation or reinforcement learning remains restrictive: tuning weights on manually written terms~\cite{tao2024difftune,dan2026prism} leaves handcrafting effort intact, whereas black-box neural costs sacrifice physical interpretability and training stability. Recent works instead use large language models (LLMs) to weight predefined MPC terms~\cite{yu2023language}, build spatial value maps~\cite{huang2023voxposer}, or write policy-training rewards~\cite{ma2024eureka,turcato2025archie}. Closest to our work, CoRAL~\cite{cicek2026coral} performs online inference-time control rather than cost learning. It calls an LLM live during each single-arm test episode to tweak MPC costs, physics estimates, and contact heuristics from logs.



In contrast, we propose an LLM-driven (GPT-Astra) framework for symbolic cost function learning in bimanual manipulation (Fig.~\ref{fig:snapshots}). During training, GPT-Astra iteratively designs a symbolic cost function that simultaneously improves closed-loop performance across diverse task variations (start states, object poses, and goals) while rejecting edits that cause regressions. After training, we lock in the learned cost function and evaluate it on unseen task variations. Unlike CoRAL's inference-time control, no computationally expensive LLM is called during deployment. With the simulator, controller, and CEM planner held fixed, gains come purely from learning a better cost and surpass handcrafted baselines even when LLM starts cost design from scratch. Beyond numerical logs, we also incorporate and ablate prior costs, video demonstrations, and execution videos. Our main contributions are:
\begin{itemize}
    \item \textbf{Closed-loop symbolic cost learning for bimanual MPC}, outperforming handcrafted baselines across box lifting, box pushing, and handover without manual feature design or weight search.
    \item \textbf{Failure-driven cost evolution analysis}, tracing how rollout failures motivate mathematical edits and priority shifts across paired multi-scene evaluations.
    \item \textbf{Controlled multimodal ablations}, isolating the roles of prior costs, a single demo video, and rollout videos.
    \item \textbf{Planning-budget evaluation}, showing strong gains even under tight trajectory-sampling budgets.
\end{itemize}

\section{Methods}
\label{sec:methodology}

\subsection{Problem Formulation}

We consider bimanual manipulation controlled via receding-horizon, sampling-based model predictive control (MPC). At each replanning step $k$, given the current system state $\mathbf{x}_k$ and task goal $\mathbf{g}$, the cross-entropy method (CEM) samples candidate control sequences $\mathbf{U}_k = \{\mathbf{u}_{0\mid k},\ldots,\mathbf{u}_{H-1\mid k}\}$ over a prediction horizon $H$, evaluates parallel physics rollouts in MJX, and approximately solves
\begin{equation}
    \mathbf{U}_k^{*} =
    \arg\min_{\mathbf{U}_k}
    \sum_{h=1}^{H}
    \ell_{s,r}({\mathbf{x}}_{h\mid k},
    \mathbf{u}_{h-1\mid k};\mathbf{x}_k,\mathbf{g}),
    \label{eq:cost_optimization}
\end{equation}
where ${\mathbf{x}}_{h\mid k}$ is the predicted state at horizon step $h$. Only the first action $\mathbf{u}_{0\mid k}^{*}$ is applied in closed-loop MuJoCo execution before replanning at step $k+1$.

Our objective is to learn the symbolic stage cost $\ell_{s,r}$---discovered under contextual setting $s$ (S1--S4) at revision $r$ (R00--R18)---so that closed-loop planning maximizes task completion and manipulation quality on unseen scenes. Rather than tuning weights on fixed basis terms or training a black-box neural cost, GPT-Astra (hereafter Astra) directly writes and refines the mathematical form of $\ell_{s,r}$, freely introducing, removing, or reformulating cost terms, state-dependent gating conditions, and weights. Throughout cost development, the simulator dynamics, low-level controller, CEM planner configuration, and task evaluation criteria remain strictly fixed; neural cost learning and automated numerical weight searches are prohibited.

\subsection{LLM-Guided Learning Loop}

\begin{figure}[t]
    \begin{minipage}[c]{0.60\columnwidth}
        \includegraphics[width=\linewidth]{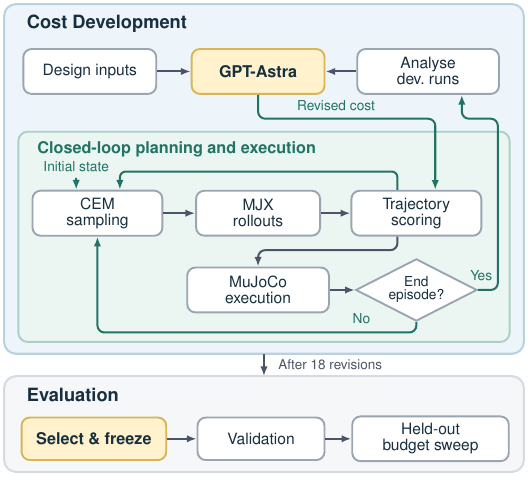}
    \end{minipage}\hfill
    \begin{minipage}[c]{0.375\columnwidth}
        \vspace{-0.8\baselineskip}
        \emergencystretch=1.5em
        \caption{Closed-loop symbolic cost learning and evaluation workflow. During cost development, GPT-Astra iteratively synthesizes and refines symbolic stage costs from closed-loop rollout evidence before freezing one formulation for validation and held-out testing.}
        \label{fig:refinement_workflow}
    \end{minipage}
\end{figure}

Cost learning follows the closed-loop iterative workflow in Fig.~\ref{fig:refinement_workflow}, which separates training-time cost development from frozen deployment evaluation. Given the task specification, robot and object geometry, and the contextual inputs available in setting $s$, Astra generates an executable symbolic cost function and evaluates it in closed-loop CEM rollouts ($500$ candidate trajectories per replanning step) across matched initial states, goals, and planner seeds.

Each revision $r$ introduces one coherent mathematical modification rather than an unattributed rewrite. After analyzing development rollouts, Astra records the motivating failure mode, a physical hypothesis explaining why the previous objective produced it, the exact mathematical edit, and the predicted change in behavior. Candidate revisions are evaluated on the same paired scenes and seeds under a fixed priority order: completing the task with appropriate manipulation posture first, minimizing unintended collisions second, and reducing completion time third. Revisions that hurt overall completion or introduce regressions are rejected in favor of better-performing revisions.

\begin{table}[t]
    \scriptsize
    \setlength{\tabcolsep}{3.2pt}
    \begin{minipage}[t]{0.45\columnwidth}
        \centering
        \caption{Protocol stages.}
        \label{tab:development_budget}
        \begin{tabular}{@{}lcc@{}}
            \toprule
            \begin{tabular}[b]{@{}l@{}}Stage\end{tabular} &
            \begin{tabular}[b]{@{}c@{}}Rev.\end{tabular} &
            \begin{tabular}[b]{@{}c@{}}Episodes\\per eval.\end{tabular} \\
            \midrule
            Smoke testing & -- & 2  \\
            Initial dev.  & 15 & 6  \\
            Expanded dev. & 3  & 20 \\
            Frozen valid. & -- & 20 \\
            Held-out eval.& -- & 50 \\
            \bottomrule
        \end{tabular}
    \end{minipage}\hfill
    \begin{minipage}[t]{0.52\columnwidth}
        \centering
        \caption{Contextual settings.}
        \label{tab:context_settings}
        \begin{tabular}{@{}lccc@{}}
            \toprule
            \begin{tabular}[b]{@{}l@{}}Setting\end{tabular} &
            \begin{tabular}[b]{@{}c@{}}Handcrafted\\cost\end{tabular} &
            \begin{tabular}[b]{@{}c@{}}Demo\\video\end{tabular} &
            \begin{tabular}[b]{@{}c@{}}Execution\\videos\end{tabular} \\
            \midrule
            S1 & No  & Yes & Yes \\
            S2 & Yes & No  & Yes \\
            S3 & Yes & Yes & No  \\
            S4 & Yes & Yes & Yes \\
            \bottomrule
        \end{tabular}
    \end{minipage}
\end{table}

The protocol in Table~\ref{tab:development_budget} is run independently for each task and setting. Smoke testing verifies execution under a 150-step cap; main episodes cap at 300 steps for box lifting and 600 for box pushing and handover across initial (R01--R15) and expanded (R16--R18, retaining the original six scenes) development. After R18, Astra selects and freezes one revision before validation on unseen scenes and held-out testing.

\subsection{Empirical Exploration Setup}
\label{sec:exploration_setup}

We study symbolic cost learning across three bimanual manipulation tasks requiring distinct inter-arm coordination (Fig.~\ref{fig:snapshots}): \emph{cooperative box lifting} over a wall obstacle to a target pose, \emph{cooperative box pushing} to a planar position and orientation target, and \emph{object handover} between arms followed by goal placement.

To isolate what information drives iterative cost learning, we compare four contextual settings (S1--S4, Table~\ref{tab:context_settings}). All settings use the exact same prompt template, task specifications, geometric models, numerical state trajectories, and evaluation metrics; S4 provides all three auxiliary sources---a handcrafted baseline cost, task example video demonstrations, and rollout execution videos---whereas S1--S3 each withhold one source. On the $50$ held-out scenes per task, we also sweep the CEM planner across $150$, $250$, $500$, $750$, and $1{,}000$ candidate trajectories per step around the $500$-candidate design budget.

We formulate four concrete hypotheses regarding the factors that shape cost learning and deployment:
\begin{itemize}
    \item \textbf{Prior handcrafted costs (withheld in S1):} We hypothesize that access to handcrafted task-specific cost helps Astra identify useful terms and build on existing costs, achieving successful, efficient execution in fewer revisions while remaining capable of designing new cost terms from scratch.
    \item \textbf{Demonstration videos (withheld in S2):} Demonstration videos illustrate coordinated two-arm postures and phase timing, such as aligning opposed grippers before closing on an object. We hypothesize that omitting those videos primarily degrades grasp and contact acquisition, where naive attraction terms cause premature or misaligned contact.
    \item \textbf{Execution videos (withheld in S3):} Scalar state logs record distances, angles, and contact flags, but can obscure awkward arm postures, tabletop scraping, or spatial detours. We hypothesize that visual rollout feedback enables Astra to diagnose and penalize these geometric pathologies.
    \item \textbf{Trajectory-sampling budget:} Because a well-shaped symbolic cost guides the optimizer smoothly across task phases, we hypothesize that gains learned at $500$ candidates will persist---and reduce reliance on dense trajectory sampling---when tested at smaller sampling budgets.
\end{itemize}

\section{Results}
\label{sec:results}

Aligned with our problem formulation, learning loop, and factor hypotheses in Section~\ref{sec:methodology}, we evaluate Astra's symbolic costs around four research questions:
\begin{description}
    \item[RQ1.] Can frozen symbolic costs---both with full context and synthesized from scratch---outperform handcrafted MPC costs on unseen bimanual scenes?
    \item[RQ2.] How do closed-loop failures drive mathematical cost revisions, and how does paired evaluation retain improvements while rejecting regressions?
    \item[RQ3.] How do prior handcrafted costs, demonstration videos, and execution videos each shape cost discovery and manipulation behavior?
    \item[RQ4.] Do the performance gains persist---and reduce trajectory-sampling requirements---across CEM planning budgets?
\end{description}

In what follows, S1--S4 and R00--R18 denote setting $s$ and revision $r$ within a run (e.g., \emph{box-push S4 R17} is revision $r=17$ developed under full context S4).

\begin{figure*}[t]
    \centering
    \includegraphics[width=\textwidth]{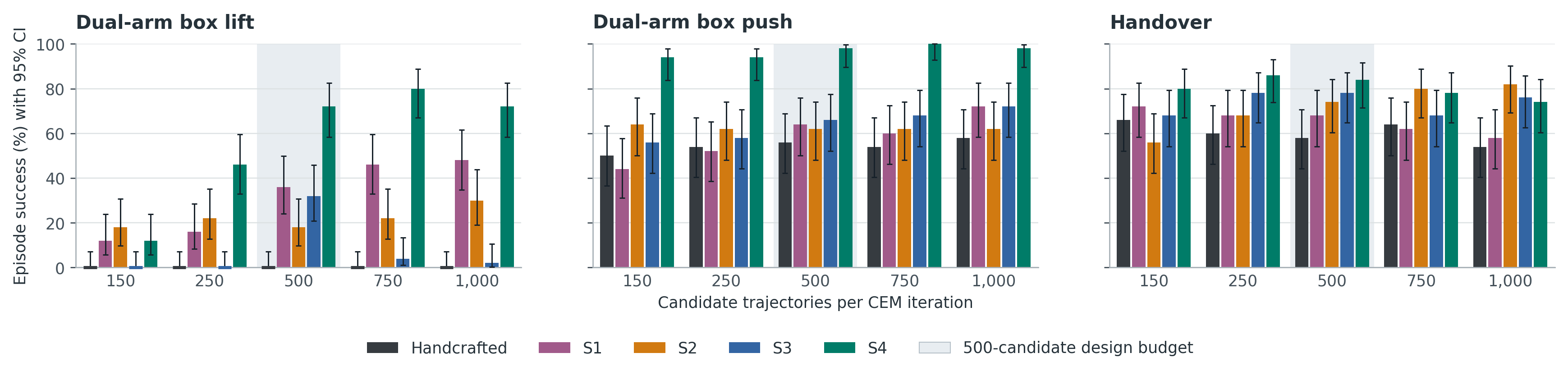}
    \vspace{-15pt}
    \caption{Held-out task success across CEM trajectory-sampling budgets for the handcrafted baseline and Astra settings S1--S4. Bars show success rates over $50$ matched scenes and planner seeds per task and budget, with $95\%$ confidence intervals. Shading highlights the $500$-candidate design budget.}
    \label{fig:success-budget}
\end{figure*}

\subsection{RQ1. Held-Out Task Success and From-Scratch Learning}
\label{sec:results-performance}

We first evaluate held-out performance at the design budget of $500$ CEM candidate trajectories per replanning step---shown in the shaded middle column of each panel in Fig.~\ref{fig:success-budget}---using each task's handcrafted cost function as the baseline for all comparisons. Across the $50$ matched held-out scene and planner-seed pairs per task, all $12$ frozen learned costs (S1--S4 across all three tasks) completed more episodes than their handcrafted baseline. Relative to the handcrafted baseline, full-context S4 achieved the highest success rate on every task: rising from $0\%$ (handcrafted) to $72\%$ (S4; $0/50$ vs.\ $36/50$, $+72$\,pp) on box lift, from $56\%$ to $98\%$ ($28/50$ vs.\ $49/50$, $+42$\,pp) on box push, and from $58\%$ to $84\%$ ($29/50$ vs.\ $42/50$, $+26$\,pp) on handover. Notably, even S1---synthesized entirely from scratch without access to the handcrafted baseline---outperformed that baseline on all three benchmarks, reaching $36\%$ ($18/50$) on box lift, $64\%$ ($32/50$) on box push, and $68\%$ ($34/50$) on handover. In paired scene-by-scene comparisons against the handcrafted baseline, S4 recovered $21$ baseline failures on box push without losing a single baseline success, and recovered $17$ failures while losing $4$ successes on handover (whereas the smaller $3$--$5$ episode gains of S1--S3 over the baseline on box push had paired $95\%$ intervals spanning zero).

Stage-level breakdowns pinpoint where the learned objectives overcame baseline bottlenecks. In \emph{box lift}, success required carrying the box over the central wall and lowering it to the target pose: with the handcrafted cost, $32/50$ episodes crossed above the wall and $17/50$ reached lowering, yet $0/50$ completed placement; under S4, $48/50$ crossed the wall, $47/50$ reached lowering, and $36/50$ completed placement. In \emph{box push} ($5$\,cm planar and $0.1$\,rad orientation tolerances), S4 reduced timeouts from $21$ to $1$. In \emph{handover} (where rigid attachment transfers once both tools meet position and orientation gates, followed by placement within $3$\,cm of the goal), $42/46$ exchanges under S4 completed placement versus $29/40$ under the handcrafted cost. Across all completed episodes, median simulated times for S4 were $14.05$\,s (lift), $18.50$\,s (push), and $22.00$\,s (handover), compared with $13.10$\,s (push) and $22.30$\,s (handover) for the handcrafted baseline; S4's higher overall push median reflects the $21$ harder scenes it newly solved rather than slower execution, as S4 was slightly faster ($13.45$\,s vs.\ $13.95$\,s) on the scenes solved by all five costs.

\begin{figure*}[t]
    \centering
    \includegraphics[width=0.80\textwidth]{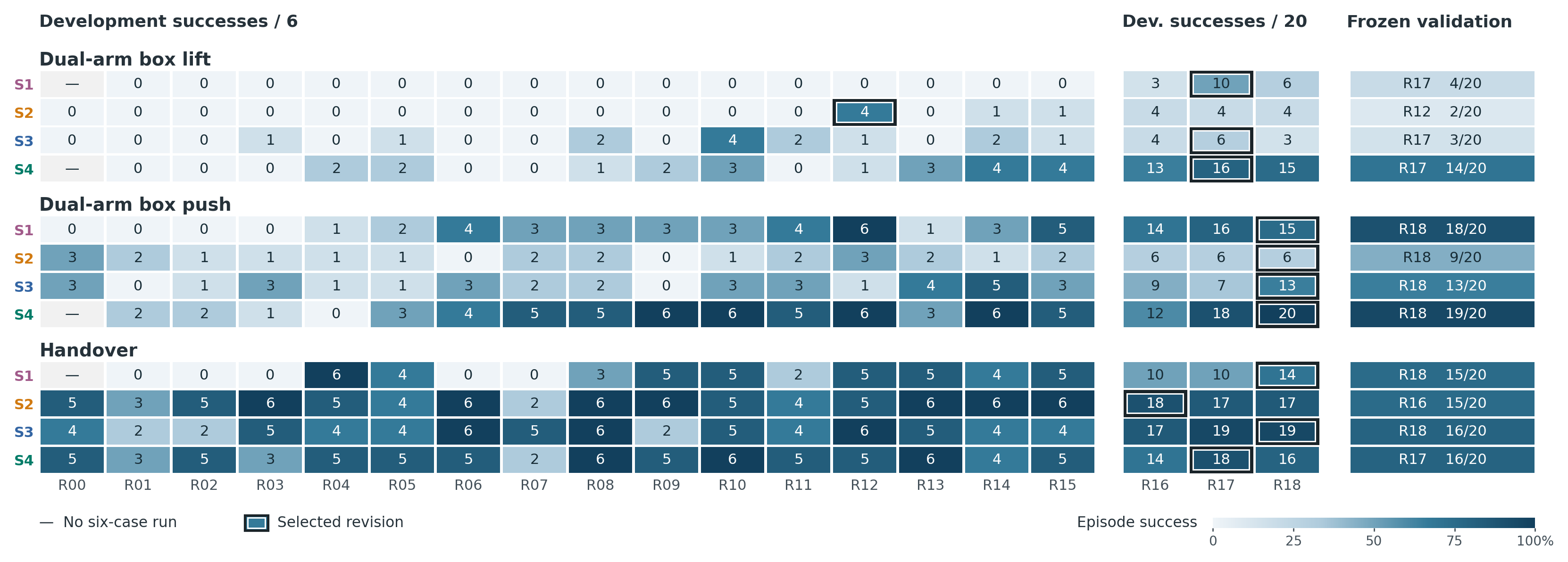}
    \vspace{-6pt}
    \caption{Cost-learning progress across all $12$ runs (settings S1--S4 per task), where cell numbers give completed episodes and color shading indicates the episode success rate ($0\%$--$100\%$). After testing R01--R15 on $6$ development scenes (R00 is an optional initial check; ``---'' means no run), revisions R16--R18 are evaluated on a larger set of $20$ development scenes (the original $6$ plus $14$ more) to check broader generalization before freezing the cost. Because later revisions can regress on previously solved scenes, Astra selects and freezes one peak revision after R18---marked by the double outline, including earlier peaks such as R12 in box-lift S2 and R16 in handover S2. That single frozen cost is then evaluated without further modification on $20$ separate validation scenes never seen during development (rightmost column) before final evaluation across CEM budgets on the $50$ held-out test scenes (Fig.~\ref{fig:success-budget}).}
    \label{fig:dev-history}
\end{figure*}

\begin{table*}[t]
\centering
\caption{Representative mathematical revisions showing how Astra used prior context and rollout feedback to resolve failure modes.}
\label{tab:rq2-cost-revision-examples}
\scriptsize
\setlength{\tabcolsep}{3pt}
\renewcommand{\arraystretch}{1.15}
\begin{tabularx}{\textwidth}{@{}
  >{\raggedright\arraybackslash}p{.115\textwidth}
  >{\raggedright\arraybackslash}p{.145\textwidth}
  >{\raggedright\arraybackslash}p{.225\textwidth}
  >{\raggedright\arraybackslash}X
  >{\raggedright\arraybackslash}p{.14\textwidth}@{}}
\toprule
\textbf{Task, setting, revisions} & \textbf{Previous cost} & \textbf{Revised cost} &
\textbf{Sources informing the revision} & \textbf{Success improvement} \\
\midrule
\textbf{Box push}\par S4\par R16 $\to$ R17
 & \(5\theta\)\par Fixed rotation weight.
 & \((5+20g)\theta\)\par
   \(g=C\bigl((0.14-d)/0.09\bigr)\).\par
   Rotation receives more weight near the goal.
 & The \textbf{original cost} used one rotation weight throughout the push.
   \textbf{Video feedback} showed boxes stalling over the target, prompting
   Astra to give the final turn more weight.
 & \(12/20 \to 18/20\)\par \textbf{+30 pp}\par 6 gained, 0 lost. \\
\addlinespace[0.7ex]
\textbf{Box lift}\par S4\par R16 $\to$ R17
 & \(6\lVert e-a\hat z\rVert_2\)\par
   Aim at an elevated point.
 & \(6\bigl(\lVert e\rVert_2+[a-e_z]_+\bigr)\)\par
   Aim at the grasp site and penalize early descent.
 & The \textbf{original cost} drew each hand toward its assigned grasp site.
   \textbf{Video feedback} showed a hand hovering above and beside its site,
   prompting Astra to change how it penalized early descent.
 & \(13/20 \to 16/20\)\par \textbf{+15 pp}\par 6 gained, 3 lost. \\
\addlinespace[0.7ex]
\textbf{Handover}\par S1\par R03 $\to$ R04
 & \(\lVert r\rVert_2\)\par
   Aim the receiver at the cube center.
 & \(\lVert r-s u\rVert_2\)\par
   \(s=0.020+0.085C(\alpha/0.7)\).\par
   Leave more room until the wrists align.
 & The \textbf{demonstration videos} informed the face-to-face wrist posture in R01.
   \textbf{Video feedback} from R03 showed the grippers still close together
   after transfer, prompting R04 to give the receiver room to align.
 & \(0/6 \to 6/6\)\par \textbf{+100 pp}\par 6 gained, 0 lost. \\
\bottomrule
\end{tabularx}
\par\smallskip
\begin{minipage}{\textwidth}\raggedright\scriptsize
\textit{Notation.} Distances are in metres and angles in radians;
\(C(x)=\min(1,\max(0,x))\) and \([x]_+=\max(0,x)\).
For box push, \(\theta\) is the predicted box--goal rotation error and \(d\) is the
measured planar goal distance, fixed for the solve.
For box lift, \(e\) is the tool-center position minus its assigned grasp site,
\(\hat z\) is world up, and the lateral error sets the approach height
\(a=\min(0.10,[\lVert e_{xy}\rVert_2-0.025]_+)\).
For handover, \(r\) is the receiver tool-center position minus the cube center,
\(u\) is the giver's outward unit tool axis, and \(\alpha\) is the receiver's
angular error relative to the required opposed wrist orientation.
Gained and lost count individual scenes that changed outcome; pp denotes percentage points.
\end{minipage}
\end{table*}

\subsection{RQ2. Hypothesis-Driven Cost Evolution and Selection}
\label{sec:results-revisions}

\begin{figure*}[t]
    \centering
    \includegraphics[width=0.27\linewidth]{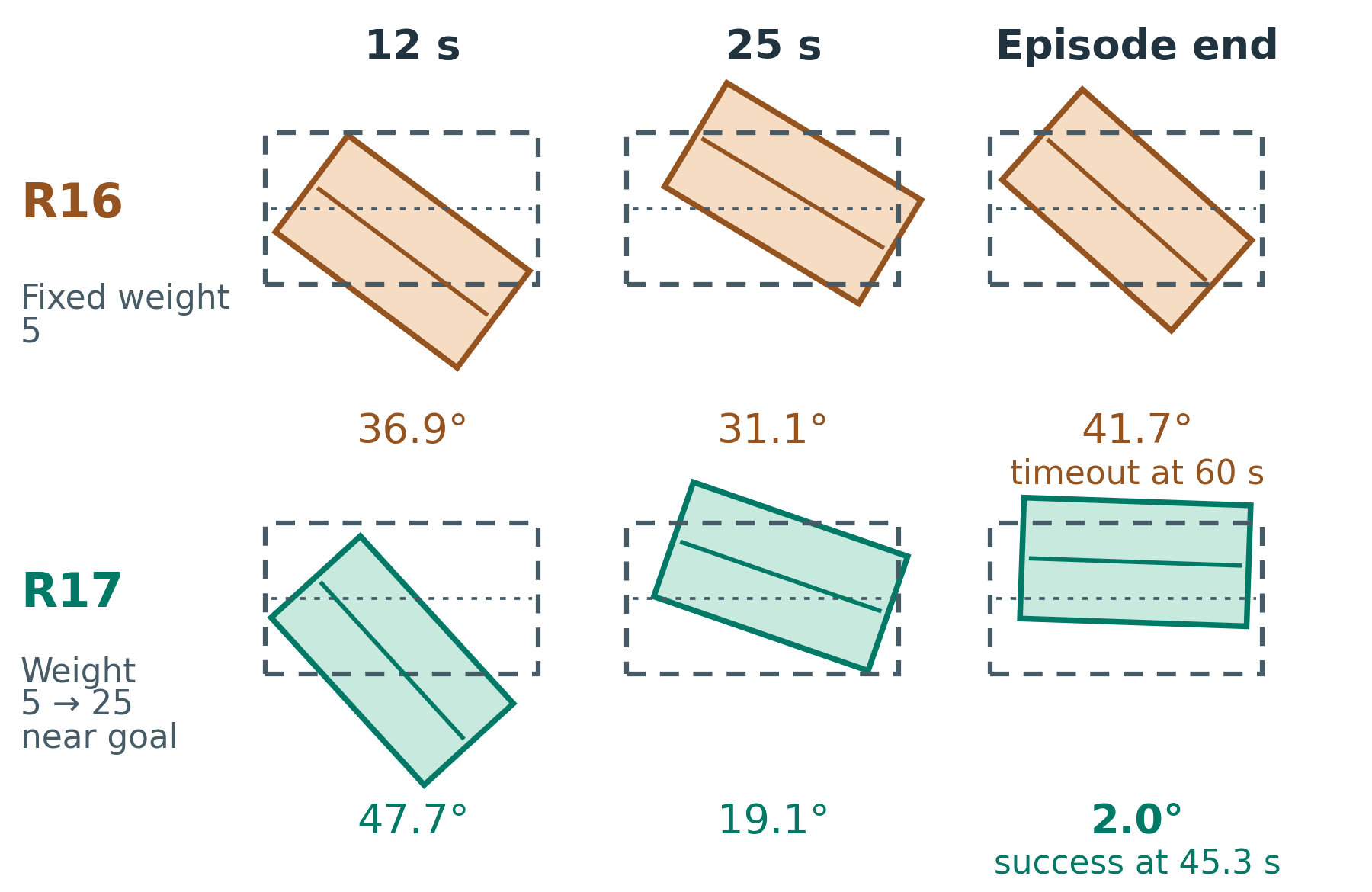}\hfill
    \includegraphics[width=0.27\linewidth]{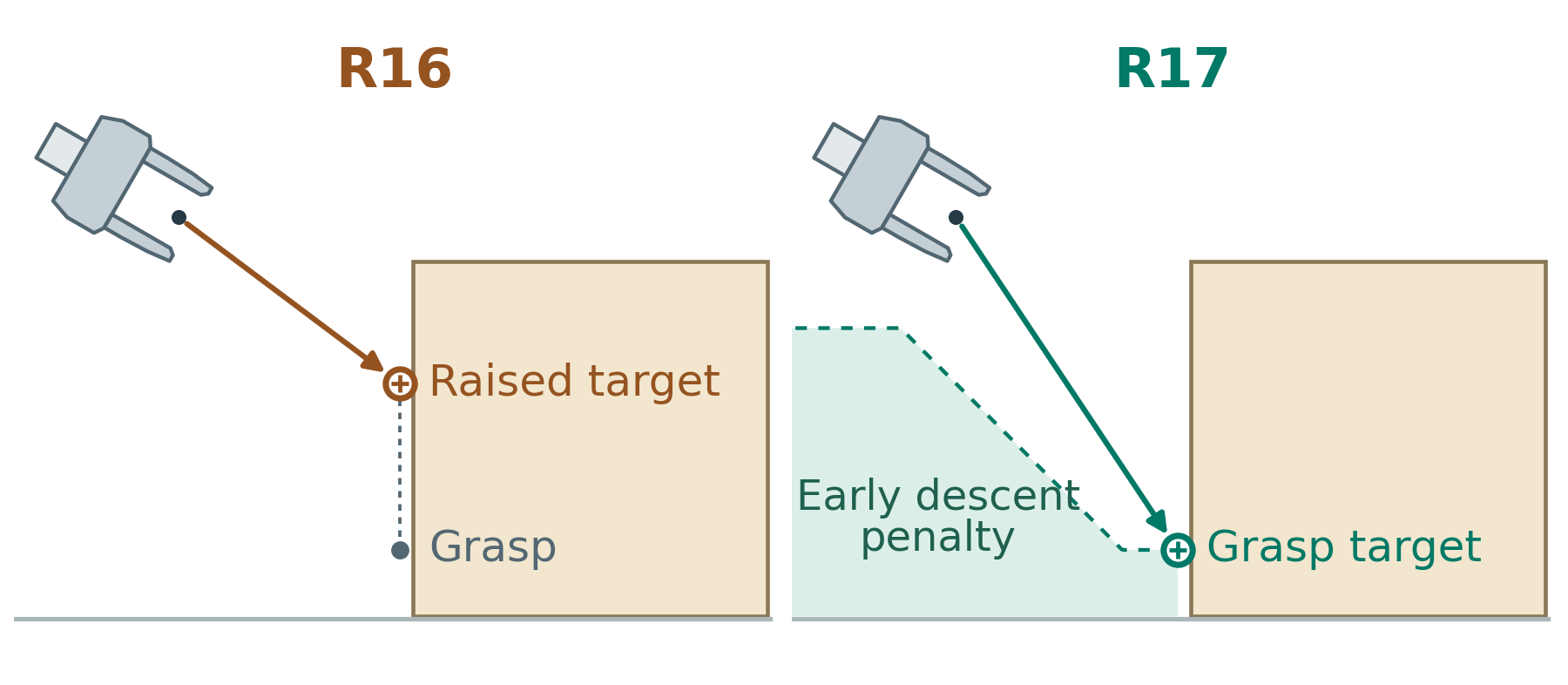}\hfill
    \includegraphics[width=0.27\linewidth]{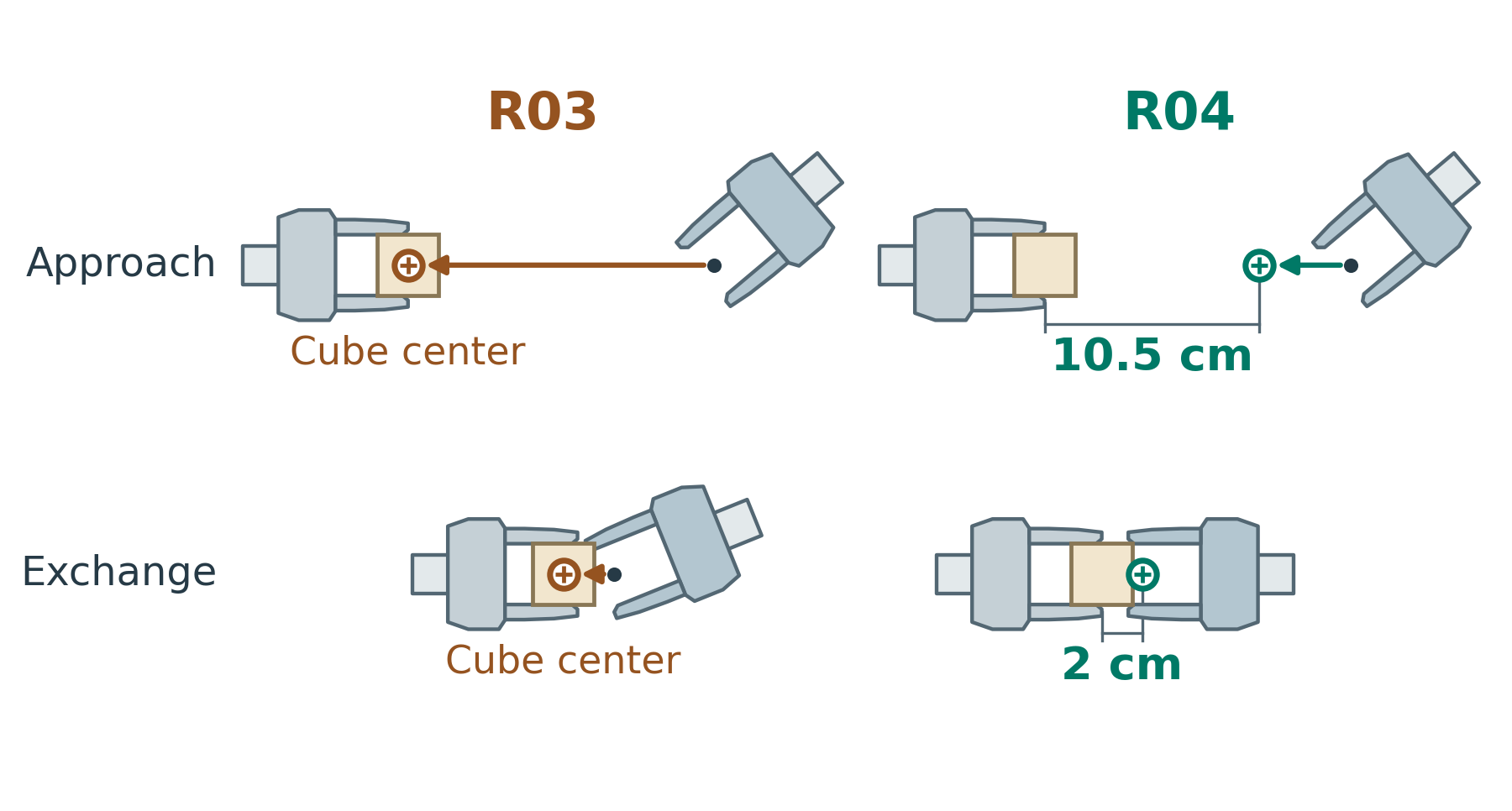}
    \vspace{-6pt}
    \caption{Physical mechanisms of the three cost revisions in Table~\ref{tab:rq2-cost-revision-examples}.
\textbf{Left (box push S4, R16 $\to$ R17):} R16's fixed rotation weight leaves the box stalled at a $41.7^\circ$ orientation error in the dashed goal zone until timeout. R17 increases the weight from $5$ to $25$ near the goal, reaching $2.0^\circ$ and succeeding at $45.3$\,s.
\textbf{Middle (box lift S4, R16 $\to$ R17):} R16's raised target leaves an elevated gripper hovering beside the box. R17 targets the grasp site and penalizes early descent while laterally offset, guiding the gripper inward before lowering.
\textbf{Right (handover S1, R03 $\to$ R04):} R03's cube-center attraction causes collisions before wrist alignment. R04 uses a standoff along the giver's tool axis that shrinks from $10.5$ to $2$\,cm as the wrists align, preserving clearance during rotation.}
    \label{fig:three_tasks}
    \vspace{-6pt}
\end{figure*}

Fig.~\ref{fig:dev-history} shows the complete $18$-revision development trajectory and frozen validation score across all $12$ runs. Rather than improving monotonically on every edit, progress arose from diagnosing concrete failure modes, testing targeted mathematical hypotheses on paired scenes, and discarding edits that caused regressions. Table~\ref{tab:rq2-cost-revision-examples} and Fig.~\ref{fig:three_tasks} trace one accepted revision per task.

\textit{Box push (S4, R16 $\to$ R17).} Six R16 episodes reached the planar goal zone but timed out before satisfying the orientation tolerance. Astra hypothesized that rotation remained underweighted once translational error became small. R17 therefore increased rotational priority near the goal, resolving these terminal-rotation failures.

\textit{Box lift (S4, R16 $\to$ R17).} In three R16 scenes, one gripper remained above and beside its grasp site until timeout. R17 provided a continuous inward gradient even when the gripper was already elevated, allowing lateral alignment while discouraging premature descent. All three pickup stalls became completed lifts and every episode reached lowering.

\textit{Handover (S1, R03 $\to$ R04).} In four R03 scenes, the grippers collided less than $0.35$\,s after exchange; in the other two, the receiver collided before completing wrist alignment. Astra attributed both failure modes to premature gripper proximity. R04 coupled the receiver's approach distance to wrist alignment, maintaining clearance as the wrist rotated and eliminating the observed collisions.

\textit{Rejecting regressions and freezing earlier revisions.} Paired scene evaluation was equally important for rejecting counterproductive hypotheses (Fig.~\ref{fig:dev-history}). In \emph{box-push S1}, R13 shifted elevated hand targets further outward to mimic a demonstrated side approach, predicting earlier bilateral engagement; instead, bilateral contact began later on three of six scenes and success dropped from $6/6$ (R12) to $1/6$, prompting Astra to discard R13. In \emph{handover S4}, R18 raised the placement target during lateral transport to deliver the cube more upright; although tilt improved, R18 gained two completions and lost four ($18/20 \to 16/20$). Enforcing the completion-first priority rule, Astra rejected R18 and froze R17---mirroring its selection of earlier peak revisions in \emph{box-lift S2} (R12) and \emph{handover S2} (R16).

\begin{table}[t]
    \centering
    \caption{Behavioral advantages at $500$ candidates when Astra had access to the handcrafted cost, demonstration videos, or execution videos during cost learning. Bold marks the setting missing each source.}
    \label{tab:information-source-advantages}
    \scriptsize
    \setlength{\tabcolsep}{2.2pt}
    \renewcommand{\arraystretch}{1.08}
    \begin{tabularx}{\columnwidth}{@{}l >{\raggedright\arraybackslash}X c rrrr@{}}
        \toprule
        Task & Behavior measured & $n$ & S1 & S2 & S3 & S4 \\
        \midrule
        \multicolumn{7}{@{}l@{}}{\textbf{Handcrafted cost} \textit{(withheld in S1)}} \\[0.2ex]
        Box push & Median time to goal (s)~$\downarrow$ & 12 & \textbf{45.85} & 12.05 & 15.85 & 13.45 \\
        Box lift & Reached lowering after wall crossing~$\uparrow$ & 25 & \textbf{15} & 19 & 18 & 24 \\
        Handover & Episodes completing cube pickup $\uparrow$ & 50 & \textbf{43} & 47 & 50 & 49 \\
        \midrule
        \multicolumn{7}{@{}l@{}}{\textbf{Demonstration videos} \textit{(1 per task, withheld in S2)}} \\[0.2ex]
        Box lift & Episodes reaching lift~$\uparrow$ & 50 & 50 & \textbf{35} & 47 & 48 \\
        Box push & Completed pushes with sideways travel~$\uparrow$ & 28 & 16 & \textbf{12} & 18 & 27 \\
        Handover & Episodes ending in placement collision~$\downarrow$ & 32 & 2 & \textbf{6} & 1 & 3 \\
        \midrule
        \multicolumn{7}{@{}l@{}}{\textbf{Execution videos} \textit{(withheld in S3)}} \\[0.2ex]
        Box lift & Pickup episodes with tabletop contact~$\downarrow$ & 50 & 0 & 32 & \textbf{41} & 2 \\
        Box push & Completed / goal-entering episodes~$\uparrow$ & var. & 32/36 & 31/31 & \textbf{33/43} & 49/50 \\
        Handover & Median lateral offset at exchange (cm)~$\downarrow$ & 32 & 6.3 & 7.5 & \textbf{13.6} & 4.8 \\
        \bottomrule
    \end{tabularx}
\end{table}

\subsection{RQ3. Role of Prior Costs, Demo Video, and Rollout Videos}
\label{sec:information-source-revisions}

Table~\ref{tab:information-source-advantages} evaluates the three context hypotheses from Section~\ref{sec:exploration_setup} by comparing each single-source omission (bold) against the three settings that received that source, with S4 providing the controlled single-source contrast.

\textit{Prior handcrafted costs improve approach and transport efficiency.} On the $12$ box-push scenes solved by all five costs, S2--S4 achieved median times to goal of $12.05$--$15.85$\,s, compared with $45.85$\,s for S1. S2--S4 benefited from the baseline's approach strategy for efficiently establishing pushing contact. S1 kept both hands elevated until both were aligned, prolonging preparation and delaying the transition to pushing. Most of S1's excess time occurred before entering the goal zone, highlighting the value of an effective approach sequence.

\textit{Demonstration videos guide staged contact and grasp acquisition.} Although S2 received opposing grasp-site coordinates from the handcrafted cost, its direct attraction to those sites reached lifting in only $35/50$ box-lift scenes, compared with $47$--$50$ of $50$ when given the demonstration videos. Demonstration-informed runs structured the approach before contact: S1 lowered open hands before closure, S3 gated inward motion on alignment, and S4 penalized descent while laterally offset. Thus, demonstration videos conveyed contact-acquisition sequencing beyond static grasp locations.

\textit{Execution videos expose postural and path failures.} In box lift, S3 detected tabletop penetration in scalar logs and added a clearance penalty, yet pickup scraping persisted in $41/50$ held-out episodes, compared with $0/50$ in S1 and $2/50$ in S4. Video feedback revealed uneven wrist and approach postures; the resulting open-posture descent in S1 R17 reduced development scraping from $17/20$ to $0/20$. In handover, videos exposed a sideways detour by the giving arm and motivated a lateral corridor penalty in S2 R14, reducing development offset from $18.5$ to $9.4$\,cm.

\subsection{RQ4. Sample Efficiency Across Planning Budgets}
\label{sec:results-budget}

Confirming our fourth hypothesis, $8$ of the $12$ learned costs outperformed their handcrafted baseline at every tested CEM budget from $150$ to $1{,}000$ candidates, including S4 on all three tasks (Fig.~\ref{fig:success-budget}). Crucially, better symbolic cost shaping substantially reduced the sampling budget required for reliable control. On box push, S4 with just $150$ candidates ($47/50$, $94\%$) surpassed the handcrafted baseline at $1{,}000$ candidates ($29/50$, $58\%$) by $36$\,pp while using $6.7\times$ fewer simulated rollouts per step, and reached $50/50$ ($100\%$) at $750$ candidates. On handover, S4 at $150$ candidates ($40/50$, $80\%$) likewise beat the handcrafted cost across every tested budget ($54\%$--$66\%$), maintaining its lead over the baseline even where S2 overtook it at $750$--$1{,}000$ candidates. On box lift, where the handcrafted cost remained at $0\%$ even at $1{,}000$ candidates, S4 reached $46\%$ at $250$ candidates and $80\%$ at $750$, while from-scratch S1 scaled steadily from $12\%$ ($150$) to $48\%$ ($1{,}000$).

The lone outlier was \emph{box-lift S3} (no execution video): although it reached $32\%$ ($16/50$) at the $500$-candidate design budget, its success fell to $0\%$ at $150$--$250$ candidates and $2\%$--$4\%$ at $750$--$1{,}000$ candidates. Consistent with its $41/50$ pickup table-contact rate in Table~\ref{tab:information-source-advantages}, tuning clearance penalties solely from scalar logs produced a narrow objective landscape sensitive to the exact development sampling density, whereas visually informed costs (S1, S2, S4) created smoother geometric funnels that transferred robustly across planning budgets.

\section{Disclaimer}
Apart from using GPT-Astra as described in Section~\ref{sec:methodology}, it also assisted with coding, data analysis, and figures (Figs.~\ref{fig:refinement_workflow}, ~\ref{fig:success-budget}, \ref{fig:dev-history}, and~\ref{fig:three_tasks}). We used GPT-Astra and Gemini Carbon to polish the manuscript text.
\section{Conclusion} 
\label{sec:conclusion}

We presented a closed-loop framework for learning symbolic stage costs in bimanual sampling-based MPC. Coupling GPT-Astra's mathematical reasoning and coding with paired multi-scene rollouts during training discovers interpretable, physically grounded objectives and freezes one cost function for deployment with zero test-time LLM overhead. Across cooperative box lifting, box pushing, and object handover, frozen learned costs outperformed handcrafted baselines---even from scratch---and remained effective under tight CEM sampling budgets. Controlled ablations also showed complementary roles for prior costs, video demonstrations, and execution videos in cost-design efficiency, staged contact acquisition, and collision-free postures. Future work will extend this framework to perception-driven state estimation and physical bimanual hardware.



\newpage
\balance
\bibliographystyle{plainnat}
\bibliography{references}

@ARTICLE{krebs2022bimanual,
  author={Krebs, Franziska and Asfour, Tamim},
  journal={IEEE Robotics and Automation Letters}, 
  title={A Bimanual Manipulation Taxonomy}, 
  year={2022},
  volume={7},
  number={4},
  url = {https://ieeexplore.ieee.org/abstract/document/9849068},
  pages={11031-11038},
  doi={10.1109/LRA.2022.3196158}}

@article{dan2026prism,
  title   = {{PRISM}: Projection-Integrated Sampling-Based
             {MPC} with Bayesian Cost Tuning for
             Bimanual Manipulation},
  author  = {Dan, Alinjar and Hurova, Iryna and
             Kruusam{\"a}e, Karl and Singh, Arun Kumar},
  journal = {arXiv preprint arXiv:2608.25666},
  year    = {2026},
  url     = {https://arxiv.org/abs/2608.25666}
}

@inproceedings{yu2023language,
  title     = {Language to Rewards for Robotic Skill Synthesis},
  author    = {Yu, Wenhao and Gileadi, Nimrod and
               Fu, Chuyuan and Kirmani, Sean and
               Lee, Kuang-Huei and Arenas, Montserrat Gonzalez and
               Chiang, Hao-Tien Lewis and Erez, Tom and
               Hasenclever, Leonard and Humplik, Jan and
               Ichter, Brian and Xiao, Ted and Xu, Peng and
               Zeng, Andy and Zhang, Tingnan and Heess, Nicolas and
               Sadigh, Dorsa and Tan, Jie and Tassa, Yuval and
               Xia, Fei},
  booktitle = {Proceedings of the 7th Conference on Robot Learning},
  series    = {Proceedings of Machine Learning Research},
  volume    = {229},
  pages     = {374--404},
  year      = {2023},
  publisher = {PMLR},
  url       = {https://proceedings.mlr.press/v229/yu23a.html}
}

@inproceedings{huang2023voxposer,
  title     = {{VoxPoser}: Composable {3D} Value Maps for
               Robotic Manipulation with Language Models},
  author    = {Huang, Wenlong and Wang, Chen and
               Zhang, Ruohan and Li, Yunzhu and
               Wu, Jiajun and Li, Fei-Fei},
  booktitle = {Proceedings of the 7th Conference on Robot Learning},
  series    = {Proceedings of Machine Learning Research},
  volume    = {229},
  pages     = {540--562},
  year      = {2023},
  publisher = {PMLR},
  url       = {https://proceedings.mlr.press/v229/huang23b.html}
}

@inproceedings{ma2024eureka,
  title     = {{Eureka}: Human-Level Reward Design via
               Coding Large Language Models},
  author    = {Ma, Yecheng Jason and Liang, William and
               Wang, Guanzhi and Huang, De-An and
               Bastani, Osbert and Jayaraman, Dinesh and
               Zhu, Yuke and Fan, Linxi and Anandkumar, Anima},
  booktitle = {International Conference on Learning Representations},
  year      = {2024},
  url       = {https://arxiv.org/abs/2310.12931}
}

@ARTICLE{lecleach2024contact,
  author={Le Cleac'h, Simon and Howell, Taylor A. and Yang, Shuo and Lee, Chi-Yen and Zhang, John and Bishop, Arun and Schwager, Mac and Manchester, Zachary},
  journal={IEEE Transactions on Robotics}, 
  title={Fast Contact-Implicit Model Predictive Control}, 
  year={2024},
  volume={40},
  number={},
  pages={1617-1629},
  url={https://ieeexplore.ieee.org/abstract/document/10384795},
  doi={10.1109/TRO.2024.3351554}}

@ARTICLE{aydinoglu2024consensus,
  author={Aydinoglu, Alp and Wei, Adam and Huang, Wei-Cheng and Posa, Michael},
  journal={IEEE Transactions on Robotics}, 
  title={Consensus Complementarity Control for Multicontact MPC}, 
  year={2024},
  volume={40},
  number={},
  url = {https://ieeexplore.ieee.org/document/10614849},
  pages={3879-3896},
  doi={10.1109/TRO.2024.3435423}}

@ARTICLE{tao2024difftune,
  author={Tao, Ran and Cheng, Sheng and Wang, Xiaofeng and Wang, Shenlong and Hovakimyan, Naira},
  journal={IEEE Robotics and Automation Letters}, 
  title={DiffTune-MPC: Closed-Loop Learning for Model Predictive Control}, 
  year={2024},
  volume={9},
  number={8},
  url={https://ieeexplore.ieee.org/abstract/document/10584257},
  pages={7294-7301},
  doi={10.1109/LRA.2024.3422836}}

@ARTICLE{zhun2026dual,
  author={Zhu, Tianqi and Mao, Jianliang and Yang, Jun and Li, Shihua},
  journal={IEEE Transactions on Robotics}, 
  title={Real-Time Dual-Arm Cooperative Manipulation Under Multiple Constraints: A Two-Stage Sampling MPC Approach}, 
  year={2026},
  volume={42},
  number={},
  url={https://ieeexplore.ieee.org/abstract/document/11488932},
  pages={1942-1960},
  doi={10.1109/TRO.2026.3686224}}

@ARTICLE{turcato2025archie,
  author={Turcato, Niccolò and Iovino, Matteo and Synodinos, Aris and Dalla Libera, Alberto and Carli, Ruggero and Falco, Pietro},
  journal={IEEE Robotics and Automation Letters}, 
  title={Towards Autonomous Reinforcement Learning for Real-World Robotic Manipulation With Large Language Models}, 
  year={2025},
  volume={10},
  number={9},
  url={https://ieeexplore.ieee.org/abstract/document/11080043},
  pages={8850-8857},
  doi={10.1109/LRA.2025.3589162}}

@inproceedings{cicek2026coral,
  title     = {{CoRAL}: Contact-Rich Adaptive {LLM}-Based
               Control for Robotic Manipulation},
  author    = {Cicek, Berk and Er, Mert Kaan and Oguz, Ozgur S.},
  booktitle = {Proceedings of Robotics: Science and Systems},
  year      = {2026},
  address   = {Sydney, Australia},
  month     = jul,
  doi       = {10.15607/RSS.2026.XXII.054},
  url       = {https://www.roboticsproceedings.org/rss22/p054.html}
}

\end{document}